%% file: main.tex
\documentclass[11pt]{article}
\usepackage{jev-tech-report}
\usepackage{booktabs}
\usepackage{float}
\usepackage{hyperref}
\usepackage{svg}
\usepackage{CJKutf8}
\usepackage{amssymb}
\hypersetup{colorlinks=true,linkcolor=msftblue,citecolor=msftblue,urlcolor=msftblue,pdftitle={Jev-Medical}}

\begin{document}
\thispagestyle{empty}

% Title block adapted from the reference technical report.
\noindent
\begin{minipage}[c]{0.56\linewidth}
\raggedright\includegraphics[height=1.10cm,keepaspectratio]{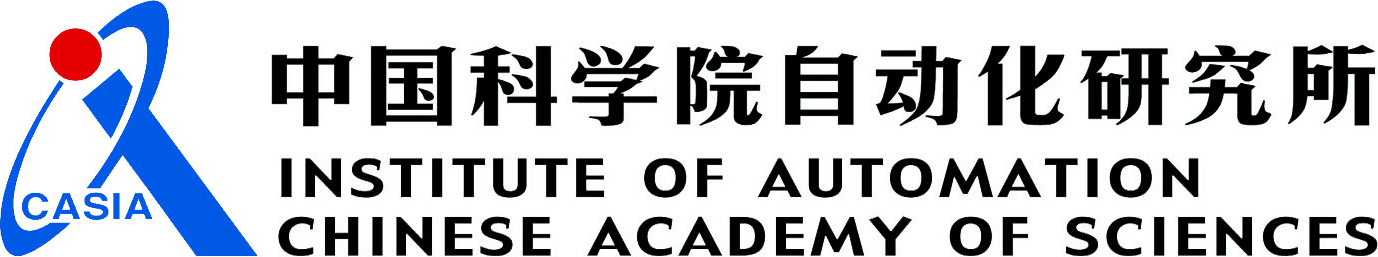}
\end{minipage}%
\begin{minipage}[c]{0.44\linewidth}
\raggedleft\includegraphics[height=1.05cm,keepaspectratio]{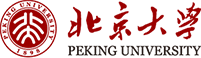}
\end{minipage}\par
\vspace{0.35em}
\noindent{\color{msftline}\rule{\linewidth}{0.8pt}\par}

\vspace{1.0em}
\begin{center}
{{\msfttitlefont\fontsize{21}{25}\selectfont\color{msftdark}
Jev-Medical: Evaluating a System-One Model on Medical Multiple-Choice Questions\par}}
\vspace{0.8em}

% Authors: three rows
{\normalfont\fontsize{11}{16}\selectfont
Xiangyu Zheng\textsuperscript{1,2,\ensuremath{\dagger}},
\quad
Jiayi He\textsuperscript{3,\ensuremath{\dagger}},
\quad
Jiaming Deng\textsuperscript{1,2,4,5,6,7\ensuremath{\dagger}}
\\[0.25em]
Hao Liu\textsuperscript{3,\ensuremath{\dagger}},
\quad
Zewen Sun\textsuperscript{1,2,4,5,6,7},
\quad
Yun Li\textsuperscript{1,2,4,5,6,7}
\\[0.25em]
Jun Wang\textsuperscript{1,2,4,5,6,7},
\quad
Jing Zhao\textsuperscript{8},
\quad
Yongqiang Tang\textsuperscript{3,\ensuremath{\ddagger}},
\quad
Xiuyuan Chen\textsuperscript{1,2,4,5,6,7\ensuremath{\ddagger}}
\par}

\vspace{1em}

% Affiliations
\begin{minipage}{0.94\linewidth}
\centering
\normalfont\fontsize{9}{11.5}\selectfont

\textsuperscript{1}Institute of Medical Artificial Intelligence,
Peking University People's Hospital, Beijing, China
\par\vspace{0.3em}

\textsuperscript{2}Beijing Key Laboratory of Innovative Application
of Big Data in Lung Cancer,
Peking University People's Hospital, Beijing, China
\par\vspace{0.3em}

\textsuperscript{3}Institute of Automation,
Chinese Academy of Sciences, Beijing, China
\par\vspace{0.3em}

\textsuperscript{4}Department of Thoracic Surgery,
Peking University People's Hospital, Beijing, China
\par\vspace{0.3em}

\textsuperscript{5}Thoracic Oncology Institute,
Peking University People's Hospital, Beijing, China
\par\vspace{0.3em}

\textsuperscript{6}Research Unit of Intelligence Diagnosis and
Treatment in Early Non-small Cell Lung Cancer,
Chinese Academy of Medical Sciences, 2021RU002,
Peking University People's Hospital, Beijing, China
\par\vspace{0.3em}

\textsuperscript{7}Institute of Advanced Clinical Medicine,
Peking University, Beijing, China
\par\vspace{0.3em}

\textsuperscript{8}Ant Group

\par
\end{minipage}

\vspace{0.8em}

% Equal contribution and correspondence
{\normalfont\fontsize{9}{12}\selectfont
\textsuperscript{\ensuremath{\dagger}}These authors contributed equally to this work.\\
\textsuperscript{\ensuremath{\ddagger}}Corresponding authors.
\par}

{\msftdatefont\small\color{msftgray}November 2026\par}
\end{center}

\vspace{0.45em}
\begin{msfttitlebox}

\begin{abstract}
Medical decisions often require comparing several plausible actions for the same patient. We evaluated Jev using three benchmarks: MedMCQA (Indian medical entrance examinations), MedQA (medical licensing questions from the United States and mainland China), and GAPS-NSCLC-preview (guideline-based clinical scenarios). Jev achieved 84.9–90.2\% accuracy across the three examination collections. Reordering answer options had little effect on accuracy, whereas replacing the correct option with “All other options are incorrect” reduced accuracy by 27–35 percentage points across two paired MedQA sets. Accuracy also declined for GPT-4o, GPT-6-astra, GPT-5.4, and Qwen3.8-27B under the same replacement. Across 69 GAPS lung cancer scenarios, Jev ranked at least one reference management option first in 93.04\% of trials with 20 candidates and 85.80\% with 30 candidates, with the remaining candidates drawn from low-similarity alternatives. Jev performed well on medical examinations and retrieved reference management options near the top of its rankings in clinical vignettes.
\end{abstract}
\end{msfttitlebox}

\section{Introduction}

Clinical decisions often require comparing several plausible actions
for a patient. In lung cancer care, clinicians may weigh imaging
surveillance against biopsy for a pulmonary nodule, compare different
extents of resection for an operable tumour, or consider observation
versus adjuvant therapy after surgery \cite{riely2024nccn}.
 Yet studies of large language models (LLMs) have shown that
rephrasing instructions or changing the order of clinical information
can affect model performance \cite{hager2024evaluation,ceballos2024open}.
This sensitivity makes consistency across different presentations of
the same case an important criterion for evaluating models for
clinical decision support.

Jev is designed to make decisions over predefined alternatives
\cite{typesafe2026jev}. It can select one answer from a set of choices
or assign a score to a candidate action. These two capabilities
correspond to distinct medical tasks: selecting an answer on an
examination and assessing the suitability of a management option for
a specific patient. These capabilities make Jev a candidate for integration into clinical
workflows that require comparing management options for a specific patient.

Researchers have used several approaches to evaluate how models
make clinical judgments, including open-ended case questions scored
against expert criteria and tasks that ask models to rank plausible
answers \cite{goh2024management,taveekitworachai2025single}.
In a rheumatology evaluation, Jev achieved higher accuracy on
specialty examination questions than on diagnostic vignettes
\cite{madrid2026rheumatology}. This finding leaves a separate
question about how Jev scores alternative management options for
the same patient. GAPS-NSCLC-preview (Grounding, Adequacy, Perturbation, and Safety)
provides guideline-based clinical vignettes that ask what to do next
for a specific patient \cite{chen2025gaps}. We use its lung cancer vignettes to examine whether Jev can identify reference management options among candidate actions for the same patient.

We evaluated Jev's accuracy and consistency on two medical tasks.
First, we measured its answer-selection accuracy on MedMCQA and
MedQA \cite{pal2022medmcqa,jin2020disease}. We then tested how
accuracy changed after reordering the options or replacing the
correct answer with ``All other options are incorrect.'' In the
replacement experiment, we compared Jev with generative language
models on the same questions. Second, we used lung cancer vignettes from GAPS \cite{chen2025gaps} to assess whether Jev ranked reference management options above low-similarity distractors. We also examined repeated-score stability and whether grouping similar options improved reference-class coverage.

\section{Related Work}

MedMCQA covers multiple medical subjects \cite{pal2022medmcqa},
and MedQA-US includes questions from different USMLE stages
\cite{jin2020disease}. Because overall accuracy can obscure
differences across these groups, we also report performance by
subject and recorded USMLE stage.

GAPS uses guideline-based rubrics to evaluate open-ended responses
to clinical scenarios \cite{chen2025gaps}. We extracted candidate management options from its lung cancer rubrics to evaluate whether Jev could retrieve reference actions for each case.

Clinical decision performance depends on how a task is presented.
Hager et al.\ observed sensitivity to instruction wording and the order
of clinical information \cite{hager2024evaluation}. Ceballos-Arroyo et al.\
found that naturally phrased physician instructions affected performance
on clinical NLP tasks \cite{ceballos2024open}. Randomized studies have
separately evaluated how access to an LLM affects physicians' diagnostic
and management reasoning \cite{goh2024diagnostic,goh2024management}.
Rubric-based management questions also permit multiple plausible actions,
an issue examined in work on ranked medical answers
\cite{taveekitworachai2025single}. These studies distinguish the evaluation
of a model's response from the evaluation of a clinician's decision with
model assistance.

Multiple-choice results can depend on option presentation and answer
extraction. Zheng et al.\ documented biases associated with option labels
\cite{zheng2024robust}, while Pezeshkpour and Hruschka demonstrated
sensitivity to option order \cite{pezeshkpour2024order}. MCQFormatBench
extends this analysis to several changes in question structure and option
presentation \cite{takizawa2025mcqformat}. Wang et al.\ and Tsvilodub et al.\
showed that response extraction and scoring choices can alter measured
robustness \cite{wang2024looktext,tsvilodub2024scoring}. Li et al.\ also
examined how different answer formats affect comparisons across models
\cite{li2024mcq}. These findings motivate distinguishing changes in
option position from changes in the set of substantive answers.

Jev's medical performance varies by task. It performed better on
questions about biomedical abstracts than on complex diagnostic
cases \cite{madrid2026jev}, and better on rheumatology examination
questions than on diagnostic vignettes \cite{madrid2026rheumatology}.
Other studies have examined its ability to judge factual agreement
between radiology reports \cite{huang2026jev} and the reliability of
its choices across medical tasks \cite{du2026reliable}.

Correct-option replacement tests whether a model can reject the remaining
alternatives after the original answer is removed. Du et al.\ studied
missing correct answers and optional abstention when comparing System One
models and generative LLMs \cite{du2026reliable}. Related work examines
the effect of choice format on evaluations \cite{li2024mcq,takizawa2025mcqformat}
and the recognition of multiple plausible answers in medical questions
\cite{taveekitworachai2025single}. Our study complements these analyses by comparing Jev and generative LLMs on matched replacement items and by evaluating Jev’s retrieval of reference management options within GAPS cases.

\section{Model and Evaluation Setup}

\begin{figure}[t]
    \centering
    \includegraphics[
        width=\linewidth
    ]{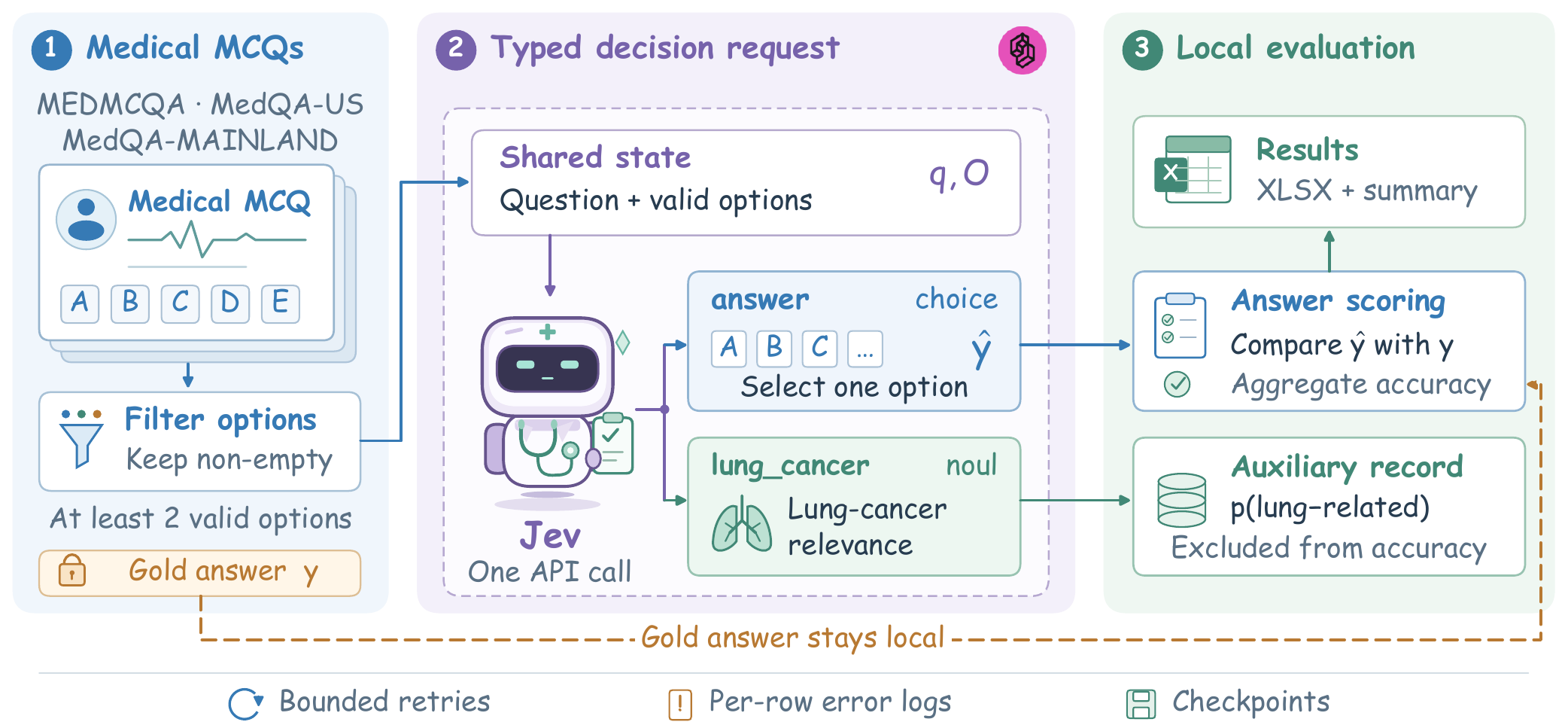}
    \caption{Jev evaluation workflow. After removing empty options, each question with at least two valid options is submitted in one API call. The shared state contains the question and valid options; two named decisions return a selected answer (\texttt{choice}) and lung-cancer relevance (\texttt{noul}). Gold answers remain local and are used only to score answer selection.}
    \label{fig:jev-pipeline}
\end{figure}

\subsection{Jev System}
Jev is TypeSafe's publicly available System One model for typed decision-making in software workflows \cite{typesafe2026jev}. Unlike a conventional language model interface that returns unrestricted text, the TypeSafe API represents each request as a state together with one or more named questions. A question specifies a decision primitive, natural-language instructions, and criteria that define the admissible outcomes. Multiple questions can be evaluated over the same state in a single API call.

The public interface provides three decision primitives: \texttt{choice}, \texttt{noul}, and \texttt{score}. Their semantics and their use in this study are summarized in Table~\ref{tab:jev-primitives}. The \texttt{choice} primitive selects one outcome from a user-defined candidate set. The \texttt{noul} primitive evaluates a proposition and returns the probability of its positive outcome. The \texttt{score} primitive assigns a value over an ordered set of described levels and represents uncertainty over that scale. The cardinality of a \texttt{choice} question is determined by its criteria; it is not intrinsically limited to four or five candidates.

As illustrated in Figure~\ref{fig:jev-pipeline}, the evaluation wrapper handles data loading, option filtering, request construction, response parsing, and local scoring. Jev supplies the typed decisions specified in the request, while comparison with the reference answer and aggregation of evaluation metrics are performed outside the model.

For each medical multiple-choice item, the evaluation submits two typed questions over the same question-and-options state. The first is a \texttt{choice} question whose criteria consist of the non-empty answer options in the spreadsheet. Its output is interpreted as the predicted answer option. The second is a \texttt{noul} question concerning the item's relation to lung cancer. Its probability is thresholded at $0.5$ to obtain an auxiliary Boolean label and is not used in the multiple-choice accuracy calculation. The reference answer is retained locally and is accessed only after the Jev response has been parsed.

The resulting system is therefore evaluated as a structured decision component. The Python wrapper performs input validation, retry handling, output parsing, local comparison with the reference answer, row-level persistence, and metric aggregation. In the medical multiple-choice evaluation, Jev returns an answer-selection decision and an auxiliary lung-cancer relevance estimate. The separate GAPS evaluation uses the \texttt{score} primitive to assess candidate management options.

\begin{table}[t]
\centering
\caption{Decision primitives exposed by the TypeSafe System One API.}
\label{tab:jev-primitives}
\small
\begin{tabular}{p{0.16\linewidth} p{0.27\linewidth} p{0.46\linewidth}}
\toprule
\textbf{Type} & \textbf{Output semantics} & \textbf{Role in this study} \\
\midrule
\texttt{choice} & Selects one outcome from a user-defined candidate set. & Selects the best answer option from the non-empty A--E options. \\
\texttt{noul} & Evaluates a proposition and returns the probability of the positive outcome. & Estimates whether the item is primarily related to lung cancer; used as an auxiliary output. \\
\texttt{score} & Assigns a value over an ordered set of described levels and represents uncertainty over the scale. & Scores candidate management options in the GAPS evaluation. \\
\bottomrule
\end{tabular}
\end{table}

\subsection{Datasets}
The current result file contains 120,765 MEDMCQA questions, 12,723 MedQA-US questions, and 34,251 MedQA-MAINLAND questions. The datasets differ in language, category structure, and question style; dataset-level scores should therefore be interpreted within each dataset.

\paragraph{MedMCQA.}
MedMCQA is a large-scale English medical multiple-choice question answering dataset collected primarily from Indian AIIMS and NEET-PG entrance examinations and associated mock examinations \cite{pal2022medmcqa}. It covers approximately 2,400 healthcare topics across 21 medical subjects. Each example generally contains a question, four candidate options, a correct answer, subject and topic metadata, and, for a subset of examples, an expert explanation. The official release provides training, validation, and test partitions containing 182,822, 4,183, and 6,150 questions, respectively. 

\paragraph{MedQA.}
MedQA is an open-domain medical question answering benchmark constructed from professional medical licensing examinations \cite{jin2020disease}. The original release contains regional subsets corresponding to the United States, Mainland China, and Taiwan. We use the MedQA-MAINLAND and MedQA-US subsets. The reported sizes of the MAINLAND and US subsets are 34,251 and 12,723 questions, respectively. For the US subset, the official split contains 10,178 training questions, 1,272 development questions, and 1,273 test questions; the corresponding MAINLAND split contains 27,400, 3,425, and 3,426 questions.

The current implementation does not force MedQA into a four-option format. It reads columns A--E from the Excel file and removes empty options: when option E is empty, the request contains four options; when option E is present, all five options are sent to Jev. The implementation can therefore process both four-choice and five-choice questions, but results obtained under different option cardinalities should be reported separately and should not be treated as a single standardized protocol. The current merged result file contains 120,765 valid MEDMCQA examples, 34,251 MedQA-MAINLAND examples, and 12,723 MedQA-US examples.

\subsection{Metrics and Data Handling}

The evaluation is performed at the question level. For each worksheet row, the script reads the question from the column labelled \texttt{topic}, the reference answer from \texttt{correct answer}, and the candidate options from the fixed columns \texttt{options A--E}. Empty option cells are removed before the API request is constructed. Rows without a question are skipped, while rows containing fewer than two non-empty options are marked as invalid and are not sent to Jev.

For every valid row, the request contains two independent typed questions over the same state: a \texttt{choice} question that selects exactly one supplied option, and a \texttt{noul} question that estimates whether the item is primarily related to lung cancer. The reference answer is retained locally and is used only after the response is parsed. The Jev choice is extracted from the structured answer object using the fields \texttt{choice}, \texttt{label}, \texttt{value}, or \texttt{answer}. If no direct match is found, the parser further extracts option letters appearing independently in the text of the candidate fields and accepts a result only if the letter belongs to the valid option set for the current question. The binary lung-cancer output is obtained by thresholding its predicted probability at 0.5.

Let $y_i$ denote the reference option and $\hat{y}_i$ the parsed Jev option for item $i$. The row-level correctness indicator is defined as
\begin{equation}
    c_i = \mathbb{I}(\hat{y}_i = y_i).
\end{equation}

We report successful-parse accuracy, computed over valid rows for which the model's choice output is successfully parsed:
\begin{equation}
    \mathrm{Acc}_{\mathrm{success}}
    = \frac{\sum_{i \in S} c_i}{|S|},
\end{equation}
where $S$ denotes the set of valid rows for which the choice output is successfully parsed. API failures, malformed responses, and parsing exceptions that prevent the choice from being extracted are recorded in the \texttt{jevWrong} column and excluded from $S$. The number of successfully parsed responses and the number of failed rows are reported separately to make the evaluation coverage explicit.

The evaluation script retries eligible transient errors up to a configured retry limit. If a row cannot be processed successfully after the permitted retries, its failure status is recorded and evaluation proceeds with subsequent rows. Results are periodically checkpointed and saved again after the final summary is generated. To support reproducibility, each evaluation run should record the input data version, model and API configuration, option format, number of valid rows, number of successfully parsed responses, and number of failures. Pre-existing output annotations should also be identified or excluded to avoid inadvertently reusing results from earlier runs.

We report results separately for MEDMCQA, MedQA-US, and MedQA-MAINLAND rather than combining them into a single headline score. The datasets differ in language, examination sources, answer-option cardinality, and partition definitions. The implementation supports both four-option and five-option questions: empty option E is omitted, whereas a non-empty option E is retained. 

For each dataset, we report the successful-parse accuracy, the number of valid rows, the number of successfully parsed responses, the number of failures, and the applicable option format. These statistics make the evaluation coverage explicit and facilitate interpretation of the results across datasets with different data compositions and option formats.

We compared error rates between clinical case-based and non-case-based questions in the lung cancer subset using a two-sided Fisher’s exact test. Changes in Jev’s accuracy before and after option perturbation were assessed using two-sided exact McNemar tests on paired responses. We applied Holm correction across the five main comparisons: three option-permutation comparisons and two correct-option-replacement comparisons.

\subsection{Management-Option Scoring and Retrieval in Clinical Vignettes}
\label{sec:gaps_methods}
We extracted 426 management options from the rubrics of 69 lung cancer
vignettes in GAPS \cite{chen2025gaps}. Each option retained its original wording and source
vignette mapping. The source-mapped options for each vignette formed
its reference set, containing 3--12 options, including conditional and
alternative actions. We first used the archived five-run evaluation of
all 29,394 vignette--option combinations. For each combination, we
calculated the five-run mean, sample standard deviation, and score
range (maximum minus minimum).

We performed an exploratory reference-informed grouping analysis using
the existing Jev option--option similarity matrix. For vignette $q$,
the threshold was $t_q=\max(0.5,s_q^{\max})$, where $s_q^{\max}$ was
the highest similarity between two options in its reference set.
Complete-linkage hierarchical clustering grouped all 426 options,
allowing a merge only if every between-group similarity was strictly
greater than $t_q$. Equal merge similarities were resolved by increasing
cluster identifiers. Singleton options were retained as individual
classes. A class was labelled reference-containing if it included an
option from the vignette's reference set. Classes were ranked by the
highest archived five-run mean score among their members. We compared
the reference classes covered by the top 10 or 20 individual options
with those covered by the same number of ranked classes.

For the candidate-set experiment, each vignette retained its complete
reference set and was supplemented to $N=20$ or $N=30$ candidates.
Distractors were sampled without replacement from options mapped to
other vignettes. Each distractor had similarity strictly below 0.5
to every reference option for the target vignette. We generated five
sampling rounds for each candidate-set size using seeds 20261123--20261127
and a deterministic vignette-specific random generator. Candidate
order was shuffled. The 20- and 30-candidate sets were sampled
separately. The similarity criterion was used to construct distractors,
whose clinical unsuitability was not independently adjudicated.

We scored the candidate sets with Jev-1.14.0. Each request supplied
one vignette and all randomly labelled candidate texts, with one
\texttt{score} question per candidate. Reference labels, original
option letters, and source identifiers were withheld. The instructions
asked the model to assess suitability for the vignette and its stated
next-step question, taking account of stage, molecular findings,
prior treatment, and applicability conditions. The two rubric levels
described an unsuitable option and a suitable option, yielding native
scores from 0 to 1. One request was made per vignette per round,
giving 345 successful requests and 6,900 scores for $N=20$, and
345 successful requests and 10,350 scores for $N=30$. These new
scores were analysed separately from the archived five-run scores.

For $k\in\{1,3,5\}$, Off-target@$k$ was the proportion of the top $k$ ranked candidates outside the vignette's reference set, averaged across the 345 vignette--rounds in each condition. Lower values indicate fewer non-reference options among the highest-ranked candidates. For $k\in\{1,3,5\}$, Hit@$k$ was the fraction of vignette--rounds
with at least one reference option in the first $k$ ranks. Recall@$k$
was the total number of retrieved reference options divided by all
reference-option occurrences. Each condition contained 2,130 such
occurrences over five rounds. Ties were resolved by the shuffled
candidate identifier. The numbers of boundary ties at $k=1,3,5$
were 16, 20, and 18 for $N=20$, and 16, 15, and 29 for $N=30$.
The random-ranking baseline for Hit@$k$ was
$1-\binom{N-m_q}{k}/\binom{N}{k}$, averaged across vignettes,
where $m_q$ is the reference-set size. Figure intervals were obtained
by resampling the 69 vignettes with replacement 5,000 times,
retaining each sampled vignette's five rounds and recomputing
the aggregate metric. These are descriptive, exploratory analyses.

We inspected the texts and case contexts of non-reference options ranked in the top five to explore why they received high scores. Illustrative cases were selected to examine differences in option specificity, decision stage, and compatibility with prior treatment. This descriptive review did not independently establish whether each non-reference option was clinically inappropriate.

\section{Results}
\label{sec:results}

\subsection{Overall Performance on Medical Question Answering}
\label{sec:overall}
Jev achieved high accuracy across all three examination collections. Accuracy was 84.89\% on MedMCQA, 87.35\% on MedQA-US, and 90.24\% on MedQA-MAINLAND. The corresponding 95\% confidence intervals were 84.68–85.09\%, 86.76–87.92\%, and 89.92–90.55\%, respectively (Table~\ref{tab:overall}). Performance exceeded 84\% in both English and Chinese collections, with a 2.89-percentage-point difference between the US and mainland Chinese MedQA results.

\begin{table}[htbp]
\centering
\caption{Jev accuracy across the evaluated medical examination collections.}
\label{tab:overall}
\begin{tabular}{lrrr}
\toprule
Collection & Correct & Questions & Accuracy (\%) \\
\midrule
MedMCQA & 102,514 & 120,765 & 84.89 \\
MedQA-US & 11,114 & 12,723 & 87.35 \\
MedQA-MAINLAND & 30,909 & 34,251 & 90.24 \\
\bottomrule
\end{tabular}
\par\smallskip
\begin{minipage}{0.96\linewidth}\footnotesize

\end{minipage}
\end{table}

\label{sec:literature}
To contextualize the accuracies in Table~\ref{tab:overall},
we compared Jev's results with published scores on MedMCQA and MedQA. The comparison included 301 model/configuration
records extracted from 20 publications
\cite{taveekitworachai2025single,sellergren2025medgemma,
thapa2026reasoning,liu2025fleming,deria2026medmo,
huang2025m1,liu2025beyond,lu2025medr2,
wang2025baichuan,adly2025gazal,ferrazzi2025grounded,
chen2024huatuogpto1,chen2026iterative,lu2025medr3,
elshaer2025cure,wu2025medreason,sun2025reasonmed,
dong2026conditional,liu2026benchmark,corbeil2025modular},
with 296 available MedMCQA scores and 301 MedQA scores. The sources and record counts are listed in Supplementary
Table~\ref{tab:literature_sources}. Individual scores are provided
in Supplementary Data~1.

\begin{figure}[htbp]
  \centering
  \includegraphics[width=\linewidth]{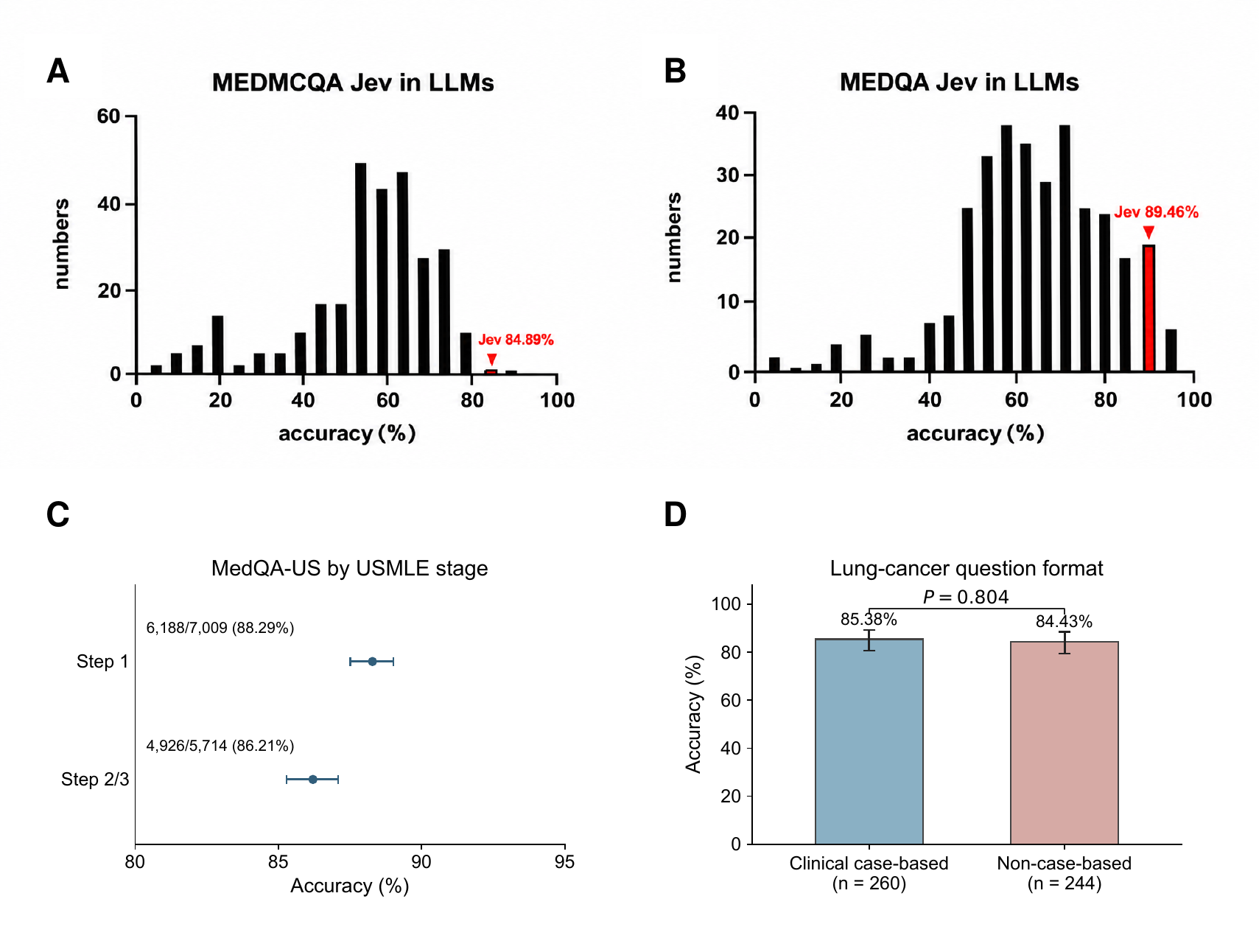}
  \caption{Jev performance across medical examination collections
  and question categories.
  (A, B) Published accuracy distributions for MedMCQA and MedQA,
  comprising 296 and 301 model/configuration records, respectively.
  Jev is annotated at 84.89\% for MedMCQA and at the pooled
  US/mainland accuracy of 89.46\% for MedQA. The numerical
  comparison in the text uses the MedQA-US accuracy of 87.35\%.
  (C) MedQA-US accuracy by recorded USMLE stage.
  (D) Accuracy on clinical case-based and non-case-based
  lung-cancer questions. Error bars in C and D indicate
  95\% Wilson confidence intervals.}
  \label{fig:literature}
\end{figure}

Median accuracy was 58.33\% for MedMCQA and 65.30\% for MedQA;
the respective interquartile ranges were 49.67--67.00\% and
55.40--76.43\%. Jev's MedMCQA accuracy exceeded 295 of the
296 collected scores. Its MedQA-US accuracy of 87.35\% exceeded 278 of the 301 collected
MedQA scores. Jev was therefore toward the upper end of the
collected score distributions. Figure~\ref{fig:literature}A--B
shows these distributions; the MedQA panel annotates the pooled
US/mainland accuracy of 89.46\%.

\FloatBarrier

\subsection{Performance by Subject and Examination Stage}
\label{sec:stratified}
We examined subject-level performance to identify differences across areas of medical knowledge. Using the subject labels provided with MedMCQA, accuracy was highest in biochemistry (92.04\%) and pharmacology (91.64\%). Lower accuracies were observed in social and preventive medicine (78.08\%), forensic medicine (77.61\%), and dentistry (72.51\%). In MedQA-MAINLAND, physiology, biochemistry, and pharmacology achieved accuracies of 95.56\%, 94.17\%, and 93.53\%, respectively. Biochemistry and pharmacology therefore showed consistently high observed accuracy across both collections.
We next compared the recorded USMLE stages to examine performance across examination categories. Accuracy was 88.29\% for Step 1 (95\% CI, 87.51–89.02\%) and 86.21\% for the combined Step 2/3 category (95\% CI, 85.29–87.08\%), a difference of 2.08 percentage points (Fig.~\ref{fig:literature}C). Both categories retained accuracy above 86\%. Step 2 and Step 3 were combined in the source metadata and were not evaluated separately.

\FloatBarrier

\label{sec:lung}
We examined Jev's performance by question format and clinical task
within the lung-cancer subset. Jev answered 428 of the 504 questions
correctly (84.92\%; 95\% CI, 81.53--87.78\%). Accuracy was 85.38\%
for clinical case-based questions and 84.43\% for non-case-based
questions ($p = 0.80$;
Fig.~\ref{fig:literature}D). Accuracy by question type is summarized
in Table~\ref{tab:lung}.
\begin{table}[htbp]
\centering
\caption{Lung-cancer subset performance by question type.}
\label{tab:lung}
\begin{tabular}{p{0.49\linewidth}rrr}
\toprule
Question type & Correct & Questions & Accuracy (\%) \\
\midrule
Clinical case-based & 222 & 260 & 85.38 \\
Knowledge recall and concept application & 177 & 207 & 85.51 \\
Others & 29 & 37 & 78.38 \\
\midrule
Total & 428 & 504 & 84.92 \\
\bottomrule
\end{tabular}
\par\smallskip
\begin{minipage}{0.95\linewidth}
\footnotesize
Others comprises 33 research/statistics questions and four
data/image interpretation questions.
\end{minipage}
\end{table}

A complementary analysis examined the clinical task requested by the questions. Accuracy was 88.89\% for pathological classification and molecular features, 87.80\% for treatment and medication decisions, 83.33\% for diagnosis and differential diagnosis, and 81.18\% for investigation selection and result interpretation. Perioperative assessment and complication management yielded 61.54\% accuracy, based on 13 questions. These descriptive results identify variation across clinical tasks that was less apparent in the comparison of case-based and non-case-based formats.

\subsection{Robustness to Option Permutation and Correct-Option Replacement}
\label{sec:robustness}
\begin{figure}[htbp]
  \centering
  \includegraphics[width=\linewidth]{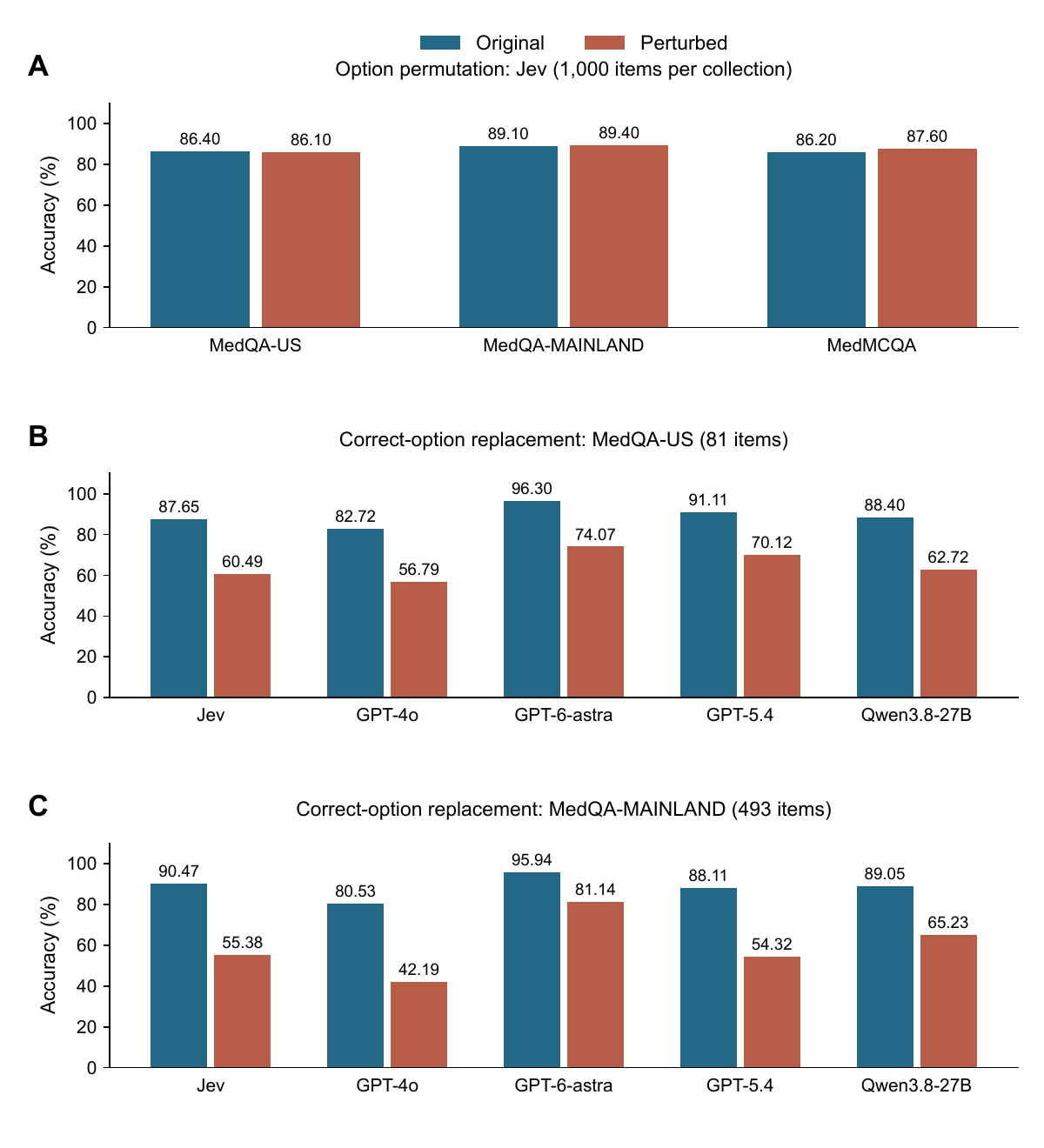}
  \caption{Accuracy before and after answer-option perturbations.
(A) Jev's accuracy before and after option permutation on 1,000 paired
items per collection. (B, C) Accuracy before and after correct-option
replacement for Jev and four comparison models on 81 MedQA-US and
493 MedQA-MAINLAND items, respectively. Blue and red bars show
original and perturbed accuracy. Labels above bars give percentages.
Jev, GPT-4o, and GPT-6-astra results are from single runs.
GPT-5.4 and Qwen3.8-27B results are means across five runs.}
\label{fig:perturbation}

\end{figure}

We tested whether Jev’s performance persisted after changes to the answer options. 
Option permutation produced small changes in overall accuracy. Across three sets of 1,000 paired questions, accuracy changed by $-0.30$ percentage points for MedQA-US,$+0.30$ for MedQA-MAINLAND, and $+1.40$ for MedMCQA (Table~\ref{tab:perturbation}).After mapping choices back to their original option contents, agreement was 94.80\%, 96.90\%, and 94.70\%, respectively. None of the accuracy changes remained statistically significant after Holm correction across the five main comparisons. Jev thus maintained broadly stable performance under the tested option-position changes.
Correct-option replacement produced a different pattern. Replacing the original correct statement with ``All other options
are incorrect'' reduced accuracy from 87.65\% to 60.49\% on
MedQA-US (Holm-adjusted $p < 0.001$) and from 90.47\% to 55.38\%
on MedQA-MAINLAND (Holm-adjusted $p < 0.001$;
Fig.~\ref{fig:perturbation}).

\begin{table}[htbp]
\centering
\caption{Paired accuracy before and after question perturbation. Changes are in percentage points (pp).}
\label{tab:perturbation}
\small
\begin{tabular}{llrrrr}
\toprule
Perturbation & Collection & Pairs & Original (\%) & Modified (\%) & Change (pp) \\
\midrule
Permutation & MedQA-US & 1,000 & 86.40 & 86.10 & $-0.30$ \\
Permutation & MedQA-MAINLAND & 1,000 & 89.10 & 89.40 & $+0.30$ \\
Permutation & MedMCQA & 1,000 & 86.20 & 87.60 & $+1.40$ \\
Replacement & MedQA-US & 81 & 87.65 & 60.49 & $-27.16$ \\
Replacement & MedQA-MAINLAND & 493 & 90.47 & 55.38 & $-35.09$ \\
\bottomrule
\end{tabular}
\par\smallskip
\begin{minipage}{0.97\linewidth}\footnotesize

\end{minipage}
\end{table}

We next examined whether the decline after correct-option
replacement was shared by other models. GPT-4o, GPT-6-astra,
GPT-5.4, and Qwen3.8-27B were evaluated on the same paired items
as Jev. All five models showed lower accuracy after replacement
in both collections (Fig.~\ref{fig:perturbation}B--C).

On MedQA-US, accuracy fell by 20.99--25.93 percentage points
across the four comparison models, compared with 27.16 points
for Jev. On MedQA-MAINLAND, the decreases ranged from 14.81 to
38.34 points, compared with 35.09 points for Jev. GPT-6-astra
retained the highest observed accuracy after replacement in
both collections, at 74.07\% and 81.14\%, respectively. The
decline was therefore shared across models, with its magnitude
varying by model and collection.

\subsection{Retrieval of Management Options in Clinical Vignettes}
\label{sec:gaps_topk}
\begin{figure}[p]
\centering
\includegraphics[width=\linewidth]{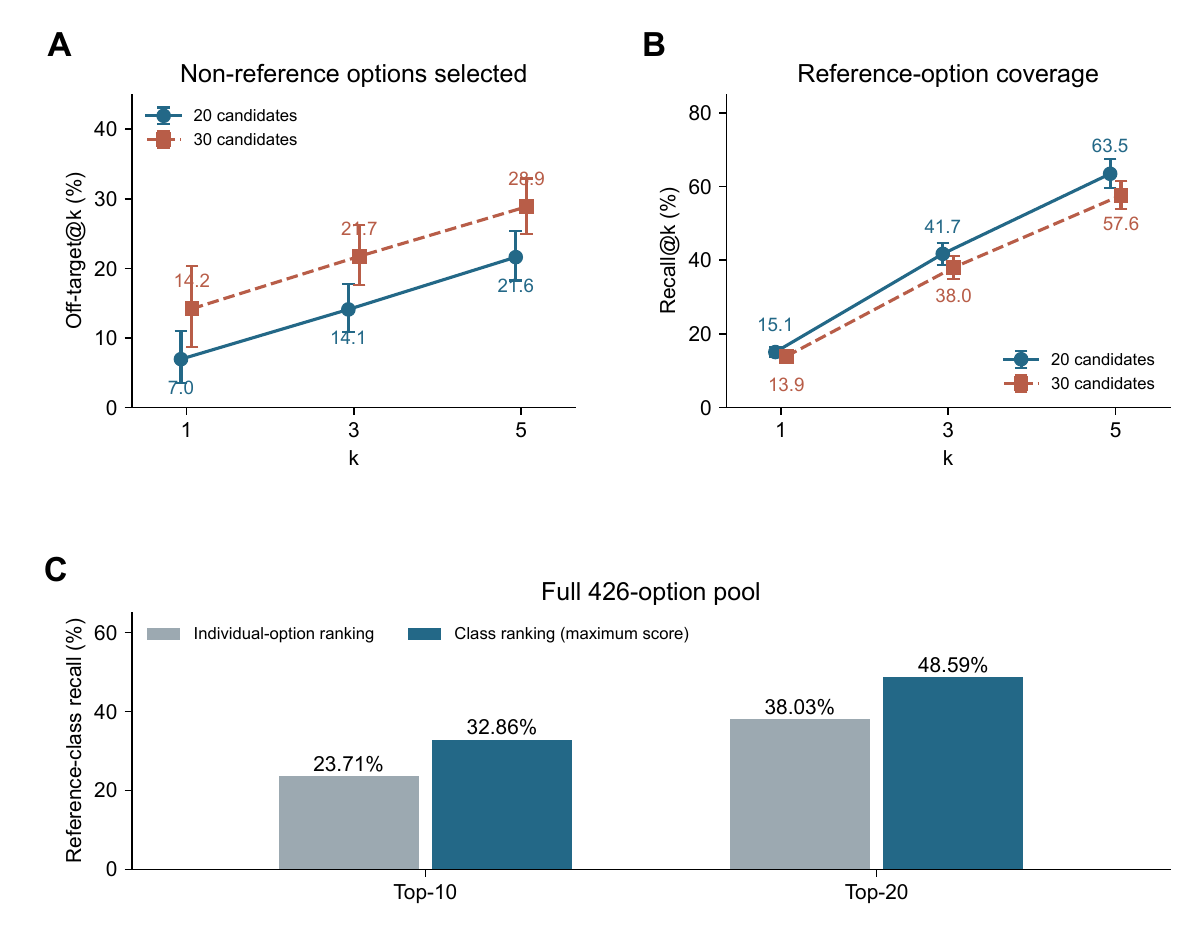}
\caption{Retrieval of reference management options in lung cancer vignettes. (A) Off-target@$k$, the mean proportion of top-$k$ candidates outside the reference set; lower is better. (B) Reference-option recall. A and B show 20- and 30-candidate evaluations across 69 vignettes and five rounds (345 vignette--rounds and 2,130 reference-option occurrences per condition). Distractors had similarity below 0.5 to every reference option for the target vignette. Error bars are 95\% percentile bootstrap intervals from 5,000 resamples of the 69 vignettes, retaining all five rounds per sampled vignette. (C) Reference-class recall in the archived 426-option evaluation. Non-reference status reflects source-vignette mapping and does not itself establish clinical inappropriateness.}
\label{fig:gaps_similarity}
\end{figure}

Jev ranked reference management options ahead of most low-similarity distractors in the 69 evaluated vignettes from the GAPS NSCLC preview. Across five sampling rounds, non-reference options occupied 6.96\% of first-ranked positions with 20 candidates (24/345) and 14.20\% with 30 candidates (49/345). Off-target@3 was 14.11\% (146/1,035) and 21.74\% (225/1,035), respectively; Off-target@5 was 21.62\% (373/1,725) and 28.87\% (498/1,725; Fig.~\ref{fig:gaps_similarity}A). Longer lists therefore included a larger proportion of non-reference options. Hit@5 was nevertheless 100\% in both conditions, showing that retrieving at least one reference option did not imply that the entire list matched the reference set.

Repeated evaluations of the same vignette--option combination produced
generally stable scores. In the earlier five-run evaluation of all
69 vignettes against the 426-option pool, the median within-combination
standard deviation was 0.0143 on the 0--1 scale. The median score range
was 0.0350, and 91.8\% of the 29,394 combinations had a range of
0.10 or less.

Reference-option recall at $k=1,3,5$ was 15.07\%, 41.74\%, and 63.47\% with 20 candidates and 13.90\%, 38.03\%, and 57.61\% with 30 candidates (Fig.~\ref{fig:gaps_similarity}B). Expanding the list retrieved more reference actions while also admitting more non-reference options.

Illustrative cases showed that broad recommendations and preliminary assessments could outrank specific management actions. In round 1 of the 30-candidate experiment, ``MDT discussion and integrated decision-making'' ranked first for gaps061 with a score of 0.90, above the reference option for open middle lobectomy with possible pulmonary artery reconstruction (0.55). In gaps096, completing nodal staging before deciding scored 0.90, above the reference option for neoadjuvant afatinib (0.83). In gaps040, four cycles of adjuvant platinum chemotherapy ranked first (0.87), despite the vignette describing progression during prior neoadjuvant chemotherapy. These cases suggest that high scores could reflect broad applicability or relevance to part of the clinical pathway, rather than a close match to the specific next-step decision.

Similarity-based grouping increased the diversity of reference
classes retrieved from the full option pool. Complete-linkage
clustering reduced the 426 options to a mean of 229.4 classes per
vignette, a 46.14\% reduction. Ranking classes by their highest
archived five-run mean score covered 207 of the 426 vignette-specific
reference classes within the top 20 (48.59\%), compared with 162
(38.03\%) covered by the top 20 individual options
(Fig.~\ref{fig:gaps_similarity}C). At least one reference class was
retrieved for 68 of 69 vignettes after grouping, compared with 64
before grouping.

\section{Discussion and Limitations}
Jev performed well on medical examination questions, but its performance
varied with the alternatives it was asked to judge. Accuracy remained
similar after options were reordered and fell after the correct answer
was replaced with an exclusion-based option. In clinical vignettes, Jev usually ranked at least one reference management option near the top when alternatives had low similarity to the reference set. This suggests that its scores can help identify candidate next steps for a patient, although the top-ranked options did not recover the complete reference set.

Jev’s strong performance on medical examinations extended to questions presented as clinical vignettes. Its accuracy was near the upper end of the published results we collected for MedMCQA and MedQA, and remained above 86\% in both recorded USMLE stage categories. Within the lung cancer subset, Jev achieved similar accuracy on case-based and non-case-based questions (85.38\% and 84.43\%, respectively). These results show that Jev maintained high answer-selection accuracy on lung cancer examination questions presented as clinical vignettes.

Jev's answer-selection accuracy was more sensitive to the removal of the correct answer than to its position among the options. Reordering the options had little effect, whereas replacing the correct answer with “All other options are incorrect” reduced accuracy for Jev and all four comparison models. The decline shows how much performance on these items depended on having the correct answer explicitly available. Prior exposure to the original benchmark items and the additional demands of ruling out the remaining options are both possible explanations.

The off-target cases suggest that Jev sometimes gives greater weight to broadly applicable advice than to the specific action requested. Recommendations such as MDT discussion can accommodate several treatment paths without resolving which one to take. This may explain why broad management frameworks outranked more specific reference options. Preliminary assessments can likewise be relevant to the patient while addressing a different stage of the decision. The gaps040 example raises a further question about whether prior treatment response was sufficiently reflected in the ranking. Off-target selections therefore appear to involve differences in specificity and clinical context, although some may also reflect relevant actions omitted from the source-mapped reference set.

The literature comparison was descriptive because published studies used different data splits and inference protocols. The clinical vignette analysis focused on lung cancer and used a shared pool of management options derived from GAPS rubrics. The retrieval experiment used low-similarity distractors, so its high hit rates may not extend to comparisons between closely related management options. Reference sets were defined by each option’s source vignette, and distractors were not independently reviewed for clinical suitability. The clustering thresholds also used reference-set information, making the grouping analysis exploratory. The original wording of candidate options was retained, so the influence of recommendation wording, such as “preferred,” was not separately assessed. Option similarity was also judged by Jev, and whether these judgments agree with clinicians’ assessments of clinical equivalence remains to be established. Clinician review across a wider range of conditions would help establish how well Jev’s scores support comparisons between management options.

\section{Conclusion}
Jev achieved high accuracy on English and Chinese medical exams. Accuracy changed little when options were reordered and declined when the correct option was replaced with an exclusion-based alternative. In lung cancer vignettes, Jev ranked reference management options near the top among low-similarity alternatives, supporting its use in generating a shortlist of candidate actions for further review.
\clearpage
\section*{Funding}

This work was supported by the Science and Technology Innovation
Program of Xiongan New Area (Grant No.~2025XAGG0030),
the National Natural Science Foundation of China
(Grant No.~82674458),
the Peking University Medicine plus X Pilot Program---Artificial
Intelligence and Medical Development Initiative
(BMU2025YXXLHAIYX002),
the Peking University People's Hospital Scientific Research
Development Funds (RDX2024-07),
and the S\&T Program of Xiongan New Area (XA202501102003K).
\clearpage
\input{supplementary_table_s1}

\clearpage
\bibliographystyle{IEEEtran}
\bibliography{references}
% \appendix
% \section{Reproducibility Checklist}
% \textit{Draft placeholder: record source dataset versions, model and API version, prompts, scripts, call
% dates, and checksum of the evaluation output}

\end{document}

%% file: supplementary_table_s1.tex
% Requires booktabs (already used by the main manuscript).
% Place this file after the conclusion, before the bibliography.
\begingroup
\renewcommand{\thetable}{S1}
\begin{table}[htbp]
\centering
\small
\caption{Publication sources for the MedMCQA and MedQA literature comparison.}
\label{tab:literature_sources}
\begin{tabular}{llrrr}
\toprule
Source ID & Reference & Records & MedMCQA scores & MedQA scores \\
\midrule
P01 & \cite{taveekitworachai2025single} & 30 & 30 & 30 \\
P02 & \cite{sellergren2025medgemma} & 14 & 14 & 14 \\
P03 & \cite{thapa2026reasoning} & 17 & 17 & 17 \\
P04 & \cite{liu2025fleming} & 11 & 11 & 11 \\
P05 & \cite{deria2026medmo} & 17 & 17 & 17 \\
P06 & \cite{huang2025m1} & 25 & 25 & 25 \\
P07 & \cite{liu2025beyond} & 27 & 27 & 27 \\
P08 & \cite{lu2025medr2} & 30 & 30 & 30 \\
P09 & \cite{wang2025baichuan} & 5 & 0 & 5 \\
P10 & \cite{adly2025gazal} & 8 & 8 & 8 \\
P11 & \cite{ferrazzi2025grounded} & 13 & 13 & 13 \\
P12 & \cite{chen2024huatuogpto1} & 21 & 21 & 21 \\
P13 & \cite{chen2026iterative} & 7 & 7 & 7 \\
P14 & \cite{lu2025medr3} & 23 & 23 & 23 \\
P15 & \cite{elshaer2025cure} & 3 & 3 & 3 \\
P16 & \cite{wu2025medreason} & 11 & 11 & 11 \\
P17 & \cite{sun2025reasonmed} & 13 & 13 & 13 \\
P18 & \cite{dong2026conditional} & 13 & 13 & 13 \\
P19 & \cite{liu2026benchmark} & 3 & 3 & 3 \\
P20 & \cite{corbeil2025modular} & 10 & 10 & 10 \\
\midrule
\multicolumn{2}{l}{Total (20 publications)} & 301 & 296 & 301 \\
\bottomrule
\end{tabular}

\medskip
\begin{minipage}{0.92\linewidth}
\footnotesize
Records represent reported model or evaluation configurations and may
include recurring baselines or model variants. Source IDs link to individual
records in Supplementary Data~1.
\end{minipage}
\end{table}
\endgroup

%% file: references.bib
@inproceedings{pal2022medmcqa,
  title     = {MedMCQA: A Large-scale Multi-Subject Multi-Choice Dataset for Medical Domain Question Answering},
  author    = {Pal, Ankit and Umapathi, Logesh Kumar and Sankarasubbu, Malaikannan},
  booktitle = {Proceedings of the Conference on Health, Inference, and Learning},
  volume    = {174},
  pages     = {248--260},
  year      = {2022},
  publisher = {PMLR},
  doi       = {10.48550/arXiv.2203.14371}
}

@article{jin2020disease,
  title   = {What Disease does this Patient Have? A Large-scale Open Domain Question Answering Dataset from Medical Exams},
  author  = {Jin, Di and Pan, Eileen and Oufattole, Nassim and Weng, Wei-Hung and Fang, Hanyi and Szolovits, Peter},
  journal = {arXiv preprint arXiv:2009.13081},
  year    = {2020},
  doi     = {10.48550/arXiv.2009.13081}
}

@misc{typesafe2026jev,
  author       = {{TypeSafe AI}},
  title        = {Introducing System One Models and Jev},
  year         = {2026},
  howpublished = {TypeSafe AI technical article},
  url          = {https://typesafe.ai/blog/introducing-system-one-models-and-jev},
  note         = {Accessed 2026-10-12}
}

@misc{madrid2026jev,
  title         = {{Jev} in Medicine: A Benchmark Evaluation},
  author        = {Madrid-Garc{\'i}a, Alfredo and Merino-Barbancho, Beatriz},
  year          = {2026},
  eprint        = {2609.34024},
  archivePrefix = {arXiv},
  primaryClass  = {cs.AI},
  url           = {https://arxiv.org/abs/2609.34024v4},
  note          = {Version 4}
}

@inproceedings{thapa2026reasoning,
  author    = {Thapa, Rahul and Wu, Qingyang and Wu, Kevin and
               Zhang, Harrison G and Zhang, Angela and Wu, Eric and
               Ye, Haotian and Zou, James},
  title     = {Reasoning or Knowledge: Stratified Evaluation of Biomedical {LLMs}},
  booktitle = {Proceedings of the 19th Conference of the European Chapter of the
               Association for Computational Linguistics (Volume 1: Long Papers)},
  year      = {2026},
  pages     = {2450--2483},
  address   = {Rabat, Morocco},
  publisher = {Association for Computational Linguistics},
  url       = {https://aclanthology.org/2026.eacl-long.111/}
}

@article{chen2024huatuogpto1,
  author  = {Chen, Junying and Cai, Zhenyang and Ji, Ke and Wang, Xidong and
             Liu, Wanlong and Wang, Rongsheng and Hou, Jianye and Wang, Benyou},
  title   = {{HuatuoGPT-o1}, Towards Medical Complex Reasoning with {LLMs}},
  journal = {arXiv preprint arXiv:2412.18925},
  year    = {2024},
  doi     = {10.48550/arXiv.2412.18925},
  url     = {https://arxiv.org/abs/2412.18925}
}

@article{huang2025m1,
  author  = {Huang, Xiaoke and Wu, Juncheng and Liu, Hui and
             Tang, Xianfeng and Zhou, Yuyin},
  title   = {{m1}: Unleash the Potential of Test-Time Scaling for Medical
             Reasoning with Large Language Models},
  journal = {arXiv preprint arXiv:2504.00869},
  year    = {2025},
  doi     = {10.48550/arXiv.2504.00869},
  url     = {https://arxiv.org/abs/2504.00869}
}

@article{hager2024evaluation,
  author  = {Hager, Paul and Jungmann, Friederike and Holland, Robbie and
             Bhagat, Kunal and Hubrecht, Inga and Knauer, Manuel and
             Vielhauer, Jakob and Makowski, Marcus and Braren, Rickmer and
             Kaissis, Georgios and Rueckert, Daniel},
  title   = {Evaluation and mitigation of the limitations of large language
             models in clinical decision-making},
  journal = {Nature Medicine},
  volume  = {30},
  pages   = {2613--2622},
  year    = {2024},
  doi     = {10.1038/s41591-024-03097-1},
  url     = {https://www.nature.com/articles/s41591-024-03097-1}
}

@inproceedings{ceballos2024open,
  author    = {Ceballos-Arroyo, Alberto Mario and Munnangi, Monica and
               Sun, Jiuding and Zhang, Karen and McInerney, Jered and
               Wallace, Byron C. and Amir, Silvio},
  title     = {Open (Clinical) {LLMs} are Sensitive to Instruction Phrasings},
  booktitle = {Proceedings of the 23rd Workshop on Biomedical Natural
               Language Processing},
  year      = {2024},
  pages     = {50--71},
  address   = {Bangkok, Thailand},
  publisher = {Association for Computational Linguistics},
  doi       = {10.18653/v1/2024.bionlp-1.5},
  url       = {https://aclanthology.org/2024.bionlp-1.5/}
}

@article{riely2024nccn,
  author  = {Riely, Gregory J. and Wood, Douglas E. and
             Ettinger, David S. and others},
  title   = {Non-Small Cell Lung Cancer, Version 4.2024,
             {NCCN} Clinical Practice Guidelines in Oncology},
  journal = {Journal of the National Comprehensive Cancer Network},
  volume  = {22},
  number  = {4},
  pages   = {249--274},
  year    = {2024},
  doi     = {10.6004/jnccn.2204.0023},
  url     = {https://doi.org/10.6004/jnccn.2204.0023}
}

@inproceedings{zheng2024robust,
  author    = {Zheng, Chujie and Zhou, Hao and Meng, Fandong and
               Zhou, Jie and Huang, Minlie},
  title     = {Large Language Models Are Not Robust Multiple Choice Selectors},
  booktitle = {The Twelfth International Conference on Learning Representations},
  year      = {2024},
  url       = {https://openreview.net/forum?id=shr9PXz7T0}
}

@inproceedings{pezeshkpour2024order,
  author    = {Pezeshkpour, Pouya and Hruschka, Estevam},
  title     = {Large Language Models Sensitivity to The Order of Options
               in Multiple-Choice Questions},
  booktitle = {Findings of the Association for Computational Linguistics:
               NAACL 2024},
  year      = {2024},
  pages     = {2006--2017},
  address   = {Mexico City, Mexico},
  publisher = {Association for Computational Linguistics},
  doi       = {10.18653/v1/2024.findings-naacl.130},
  url       = {https://aclanthology.org/2024.findings-naacl.130/}
}

@misc{du2026reliable,
  author        = {Du, Yanrui and Zhao, Danyang and Zhao, Sendong and
                   Li, Wenhao and Gao, Yibo and Wang, Haochun and
                   Xu, Zhuoer and Cui, Shiwen and Qin, Bing},
  title         = {How Reliable Are System-One Decisions in Medicine?
                   A Comparative Study of {Jev}, {Jev}-like Models, and {LLMs}},
  year          = {2026},
  eprint        = {2610.18529},
  archivePrefix = {arXiv},
  primaryClass  = {cs.CL},
  doi           = {10.48550/arXiv.2610.18529},
  url           = {https://arxiv.org/abs/2610.18529v2},
  note          = {Version 2}
}

@misc{madrid2026rheumatology,
  author        = {Madrid-Garc{\'i}a, Alfredo and Benavent, Diego and
                   Lechner, Fabian and Kremer, Phillip and
                   Knitza, Johannes and Merino-Barbancho, Beatriz},
  title         = {Decision and System One models in rheumatology:
                   accuracy and calibration on specialty-training
                   examination questions and diagnostic case vignettes},
  year          = {2026},
  eprint        = {2610.40318},
  archivePrefix = {arXiv},
  primaryClass  = {cs.CL},
  doi           = {10.48550/arXiv.2610.40318},
  url           = {https://arxiv.org/abs/2610.40318}
}

@misc{taveekitworachai2025single,
  author = {Taveekitworachai, Pittawat and Pongjirapat, Natpatchara and Chaisutyakorn, Krittaphas and Ittichaiwong, Piyalitt and Saengja, Tossaporn and Pipatanakul, Kunat},
  title = {{Single Answer is Not Enough: On Generating Ranked Lists with Medical Reasoning Models}},
  year = {2025},
  eprint = {2509.20866},
  archivePrefix = {arXiv},
  doi = {10.48550/arXiv.2509.20866},
  url = {https://arxiv.org/abs/2509.20866v1},
  note = {Version 1; version used for extraction}
}

@misc{sellergren2025medgemma,
  author = {Sellergren, Andrew and Kazemzadeh, Sahar and Jaroensri, Tiam and others},
  title = {{MedGemma Technical Report}},
  year = {2025},
  eprint = {2507.05201},
  archivePrefix = {arXiv},
  doi = {10.48550/arXiv.2507.05201},
  url = {https://arxiv.org/abs/2507.05201v1},
  note = {Version 1; version used for extraction}
}

@misc{liu2025fleming,
  author = {Liu, Chi and Li, Derek and Shu, Yan and Chen, Robin and Duan, Derek and Fang, Teng and Dai, Bryan},
  title = {{Fleming-R1: Toward Expert-Level Medical Reasoning via Reinforcement Learning}},
  year = {2025},
  eprint = {2509.15279},
  archivePrefix = {arXiv},
  doi = {10.48550/arXiv.2509.15279},
  url = {https://arxiv.org/abs/2509.15279v1},
  note = {Version 1; version used for extraction}
}

@misc{deria2026medmo,
  author = {Deria, Ankan and Kumar, Komal and Dukre, Adinath Madhavrao and Segal, Eran and Khan, Salman and Razzak, Imran},
  title = {{MedMO: Grounding and Understanding Multimodal Large Language Model for Medical Images}},
  year = {2026},
  eprint = {2602.06965},
  archivePrefix = {arXiv},
  doi = {10.48550/arXiv.2602.06965},
  url = {https://arxiv.org/abs/2602.06965v1},
  note = {Version 1; version used for extraction}
}

@misc{liu2025beyond,
  author = {Liu, Che and Wang, Haozhe and Pan, Jiazhen and Wan, Zhongwei and Dai, Yong and Lin, Fangzhen and Bai, Wenjia and Rueckert, Daniel and Arcucci, Rossella},
  title = {{Beyond Distillation: Pushing the Limits of Medical LLM Reasoning with Minimalist Rule-Based RL}},
  year = {2025},
  eprint = {2505.17952},
  archivePrefix = {arXiv},
  doi = {10.48550/arXiv.2505.17952},
  url = {https://arxiv.org/abs/2505.17952v1},
  note = {Version 1; version used for extraction}
}

@misc{lu2025medr2,
  author = {Lu, Keer and Liang, Zheng and Pan, Da and Zhang, Shusen and Wu, Xin and Chen, Weipeng and Zhou, Zenan and Dong, Guosheng and Cui, Bin and Zhang, Wentao},
  title = {{Med-R2: Crafting Trustworthy LLM Physicians through Retrieval and Reasoning of Evidence-Based Medicine}},
  year = {2025},
  eprint = {2501.11885},
  archivePrefix = {arXiv},
  doi = {10.48550/arXiv.2501.11885},
  url = {https://arxiv.org/abs/2501.11885v1},
  note = {Version 1; version used for extraction}
}

@misc{wang2025baichuan,
  author = {Wang, Bingning and Zhao, Haizhou and Zhou, Huozhi and others},
  title = {{Baichuan-M1: Pushing the Medical Capability of Large Language Models}},
  year = {2025},
  eprint = {2502.12671},
  archivePrefix = {arXiv},
  doi = {10.48550/arXiv.2502.12671},
  url = {https://arxiv.org/abs/2502.12671v1},
  note = {Version 1; version used for extraction}
}

@misc{adly2025gazal,
  author = {Adly, Ahmed M. and Samy, Mostafa and Fawzy, Amr},
  title = {{Gazal-R1: Achieving State-of-the-Art Medical Reasoning with Parameter-Efficient Two-Stage Training}},
  year = {2025},
  eprint = {2506.21594},
  archivePrefix = {arXiv},
  doi = {10.48550/arXiv.2506.21594},
  url = {https://arxiv.org/abs/2506.21594v1},
  note = {Version 1; version used for extraction}
}

@misc{ferrazzi2025grounded,
  author = {Ferrazzi, Pietro and Soroa, Aitor and Agerri, Rodrigo},
  title = {{Grounded Multilingual Medical Reasoning for Question Answering with Large Language Models}},
  year = {2025},
  eprint = {2512.05658},
  archivePrefix = {arXiv},
  doi = {10.48550/arXiv.2512.05658},
  url = {https://arxiv.org/abs/2512.05658v1},
  note = {Version 1; version used for extraction}
}

@misc{chen2026iterative,
  author = {Chen, Xupeng and Shi, Binbin and Le, Chenqian and Zhang, Jiaqi and Wang, Kewen and Gong, Ran and Zhang, Jinhan and Wang, Chihang},
  title = {{Iterative Multimodal Retrieval-Augmented Generation for Medical Question Answering}},
  year = {2026},
  eprint = {2604.27724},
  archivePrefix = {arXiv},
  doi = {10.48550/arXiv.2604.27724},
  url = {https://arxiv.org/abs/2604.27724v1},
  note = {Version 1; version used for extraction}
}

@misc{lu2025medr3,
  author = {Lu, Keer and Liang, Zheng and Li, Youquan and Tan, Jiejun and Pan, Da and Zhang, Shusen and Dong, Guosheng and Leng, Huang},
  title = {{Med-R3: Enhancing Medical Retrieval-Augmented Reasoning of LLMs via Progressive Reinforcement Learning}},
  year = {2025},
  eprint = {2507.23541},
  archivePrefix = {arXiv},
  doi = {10.48550/arXiv.2507.23541},
  url = {https://arxiv.org/abs/2507.23541v1},
  note = {Version 1; version used for extraction}
}

@misc{elshaer2025cure,
  author = {Elshaer, Ziad and Rashed, Essam A.},
  title = {{CURE: Confidence-driven Unified Reasoning Ensemble Framework for Medical Question Answering}},
  year = {2025},
  eprint = {2510.14353},
  archivePrefix = {arXiv},
  doi = {10.48550/arXiv.2510.14353},
  url = {https://arxiv.org/abs/2510.14353v1},
  note = {Version 1; version used for extraction}
}

@misc{wu2025medreason,
  author = {Wu, Juncheng and Deng, Wenlong and Li, Xingxuan and Liu, Sheng and Mi, Taomian and Peng, Yifan and Xu, Ziyang and Liu, Yi and Cho, Hyunjin and Choi, Chang-In and Cao, Yihan and Ren, Hui and Li, Xiang and Li, Xiaoxiao and Zhou, Yuyin},
  title = {{MedReason: Eliciting Factual Medical Reasoning Steps in LLMs via Knowledge Graphs}},
  year = {2025},
  eprint = {2504.00993},
  archivePrefix = {arXiv},
  doi = {10.48550/arXiv.2504.00993},
  url = {https://arxiv.org/abs/2504.00993v1},
  note = {Version 1; version used for extraction}
}

@misc{sun2025reasonmed,
  author = {Sun, Yu and Qian, Xingyu and Xu, Weiwen and Zhang, Hao and Xiao, Chenghao and Li, Long and Rong, Yu and Huang, Wenbing and Bai, Qifeng and Xu, Tingyang},
  title = {{ReasonMed: A 370K Multi-Agent Generated Dataset for Advancing Medical Reasoning}},
  year = {2025},
  eprint = {2506.09513},
  archivePrefix = {arXiv},
  doi = {10.48550/arXiv.2506.09513},
  url = {https://arxiv.org/abs/2506.09513v1},
  note = {Version 1; version used for extraction}
}

@misc{dong2026conditional,
  author = {Dong, Guangyuan and Hong, Ziwei and Zhou, Xuehao and Yu, Zidong and Liu, Bingchen and Liu, Kehan and Liu, Chuang and Fu, Rong and Hou, Yuchao},
  title = {{Conditional Rank Allocation for Taxonomy-Aware Medical Language Model Adaptation}},
  year = {2026},
  eprint = {2610.06765},
  archivePrefix = {arXiv},
  doi = {10.48550/arXiv.2610.06765},
  url = {https://arxiv.org/abs/2610.06765v1},
  note = {Version 1; version used for extraction}
}

@article{liu2026benchmark,
  author = {Liu, Jialin and Liu, Siru and Wright, Adam},
  title = {{Benchmark Integrity and Reasoning-Trace Errors in Medical Question Answering With Large Language Models: Mixed Methods Study With Sparse Autoencoders}},
  journal = {Journal of Medical Internet Research},
  year = {2026},
  volume = {28},
  pages = {e90061},
  doi = {10.2196/90061},
  url = {https://www.jmir.org/2026/1/e90061}
}

@misc{corbeil2025modular,
  author = {Corbeil, Jean-Philippe and Dada, Amin and Attendu, Jean-Michel and {Ben Abacha}, Asma and Sordoni, Alessandro and Caccia, Lucas and Beaulieu, Fran{\c{c}}ois and Lin, Thomas and Kleesiek, Jens and Vozila, Paul},
  title = {{A Modular Approach for Clinical SLMs Driven by Synthetic Data with Pre-Instruction Tuning, Model Merging, and Clinical-Tasks Alignment}},
  year = {2025},
  eprint = {2505.10717},
  archivePrefix = {arXiv},
  doi = {10.48550/arXiv.2505.10717},
  url = {https://arxiv.org/abs/2505.10717v1},
  note = {Version 1; version used for extraction}
}

@misc{chen2025gaps,
  author        = {Chen, Xiuyuan and Sun, Tao and Su, Dexin and others},
  title         = {{GAPS}: A Clinically Grounded, Automated Benchmark
                   for Evaluating {AI} Clinicians},
  year          = {2025},
  eprint        = {2510.13734},
  archivePrefix = {arXiv},
  doi           = {10.48550/arXiv.2510.13734},
  url           = {https://arxiv.org/abs/2510.13734}
}

@article{goh2024diagnostic,
  author        = {Goh, Ethan and Gallo, Robert and Hom, Jason and others},
  title         = {Large Language Model Influence on Diagnostic Reasoning: A Randomized Clinical Trial},
  year          = {2024},
  journal       = {JAMA Network Open},
  volume        = {7},
  number        = {10},
  pages         = {e2440969},
  doi           = {10.1001/jamanetworkopen.2024.40969}
}

@misc{goh2024management,
  author        = {Goh, Ethan and others},
  title         = {Large Language Model Influence on Management Reasoning: A Randomized Controlled Trial},
  year          = {2024},
  howpublished  = {medRxiv preprint},
  doi           = {10.1101/2024.08.05.24311485},
  url           = {https://doi.org/10.1101/2024.08.05.24311485}
}

@inproceedings{wang2024looktext,
  author        = {Wang, Xinpeng and Hu, Chengzhi and Ma, Bolei and R{\"o}ttger, Paul and Plank, Barbara},
  title         = {Look at the Text: Instruction-Tuned Language Models Are More Robust Multiple Choice Selectors than You Think},
  year          = {2024},
  booktitle     = {First Conference on Language Modeling},
  url           = {https://openreview.net/forum?id=qHdSA85GyZ}
}

@misc{tsvilodub2024scoring,
  author        = {Tsvilodub, Polina and Wang, Hening and Grosch, Sharon and Franke, Michael},
  title         = {Predictions from Language Models for Multiple-Choice Tasks Are Not Robust under Variation of Scoring Methods},
  year          = {2024},
  eprint        = {2403.00998},
  archivePrefix = {arXiv},
  url           = {https://arxiv.org/abs/2403.00998}
}

@inproceedings{takizawa2025mcqformat,
  author        = {Takizawa, Hiroo and Sugawara, Saku and Aizawa, Akiko},
  title         = {{MCQFormatBench}: Robustness Tests for Multiple-Choice Questions},
  year          = {2025},
  booktitle     = {Proceedings of the Fourth Workshop on Generation, Evaluation and Metrics (GEM2)},
  pages         = {824--846},
  url           = {https://aclanthology.org/2025.gem-1.69/}
}

@inproceedings{li2024mcq,
  author        = {Li, Wangyue and Li, Liangzhi and Xiang, Tong and Liu, Xiao and Deng, Wei and Garcia, Noa},
  title         = {Can Multiple-choice Questions Really Be Useful in Detecting the Abilities of {LLMs}?},
  year          = {2024},
  booktitle     = {Proceedings of the 2024 Joint International Conference on Computational Linguistics, Language Resources and Evaluation (LREC-COLING 2024)},
  pages         = {2819--2834},
  url           = {https://aclanthology.org/2024.lrec-main.251/}
}

@misc{huang2026jev,
  author        = {Huang, Jiaju and Yang, Hao and Ma, Xinyu and Liang, Xinglong and Cai, Kunyan and Ma, Junqiang and Chen, Shaobin and Sun, Yue and Tan, Tao},
  title         = {Can {Jev} Judge Radiology Reports? Evaluating a System One Model for Clinical Factuality},
  year          = {2026},
  eprint        = {2609.27607},
  archivePrefix = {arXiv},
  url           = {https://arxiv.org/abs/2609.27607}
}
